\documentclass{jmlr}

\usepackage{booktabs}
\usepackage{multirow}
\usepackage{tikz}
\usepackage{xcolor}
\newcommand{\venue}[1]{\hfill{\color{gray}\tiny(#1)}}

\usetikzlibrary{positioning,arrows.meta,fit,backgrounds}

\renewcommand{\cite}{\citep}

\makeatletter
\renewcommand{\ps@jmlrtps}{%
  \let\@mkboth\@gobbletwo
  \let\@oddhead\@empty
  \let\@evenhead\@empty
  \def\@oddfoot{\hfill\small\rmfamily\thepage\hfill}%
  \let\@evenfoot\@oddfoot
}
\makeatother

\title[ConWise-FT: Image Projector Adaptation for Biomedical VLMs]{
ConWise-FT: Fine-Tuning and Blending the Image Projector for Few-Shot Biomedical VLM Adaptation
}

\author{\Name{Alper Bah\c{c}ekap\i l\i} \Email{alper.bahcekapili@metu.edu.tr}\\
\Name{Emre Akba\c{s}}
\\
\addr Department of Computer Engineering, Middle East Technical University, Ankara, T\"urkiye}

\newcommand{\Winit}{W_{\mathrm{init}}}

\newcommand{\abl}{\alpha}

\begin{document}

\maketitle

\begin{abstract}
Recent methods for few-shot adaptation of biomedical vision-language models (VLMs) add prompts, prototype learners or adapters to the model. 
These additions complicate training and, in some methods, inference as well, often unnecessarily. 
We propose ConWise-FT, a new few-shot adaptation method that fine-tunes only the image projection layer of BiomedCLIP and adds no new parameters. 
It keeps the image encoder and the full text pipeline frozen and updates the image projection layer with a cross-entropy loss and a supervised contrastive term. 
Selecting hyperparameters on just a few validation examples is unreliable, and some few-shot methods avoid validation altogether. 
Since training is lightweight (fine-tuning only one layer, the projector, on cached features), ConWise-FT instead trains projectors for all configurations of a fixed hyperparameter grid in one batched run. 
Then, it blends each trained projector back towards the pre-trained weights with a mixing weight chosen on validation, and averages the blends into a single projector. 
Once the features are cached, the whole procedure takes a median of under two minutes on one GPU. 
The VLM's inference path is kept intact, so inference costs the same as zero-shot BiomedCLIP. 
On the 11-dataset BiomedCoOp benchmark and among methods that keep BiomedCLIP's inference path, including BiomedCoOp, CLIP-SVD and ProLIP, ConWise-FT has the highest average accuracy at every shot count when compared on the same datasets (67.70\% on average over 1 to 16 shots, against 64.17\% for BiomedCoOp). 
It also has the highest average accuracy on unseen target datasets (domain generalization) among the compared methods, and a higher base-to-novel harmonic mean than BiomedCoOp at some cost in novel-class accuracy. Code is publicly available at \href{https://github.com/alperbahcekapili/conwise-ft-biomedclip}{github.com/alperbahcekapili/conwise-ft-biomedclip}.
\end{abstract}


\section{Introduction}

Expert annotation is the bottleneck of most medical image classification problems.
As a result, it is both typical and reasonable for a clinical task to start in the few-shot regime, with only one to sixteen labeled images per class.  
Biomedical vision-language models such as BiomedCLIP~\citep{zhang2023biomedclip} make this regime workable: a class name alone already gives a usable zero-shot classifier (one that needs no labeled images), and a handful of labeled images can improve it.

Recent methods for this setting add new trainable parts to the model: CoOp~\citep{zhou2022coop} learns context tokens (learnable prompt vectors) for the text encoder, BiomedCoOp~\citep{biomedcoop2025} regularizes them with LLM-generated prompt ensembles, Evi-Steer~\citep{koleilat2026evisteer} inserts uncertainty-gated adapters into both encoders, and BiomedCCPL~\citep{cui2026biomedccpl} builds image-conditioned prompts from multi-scale patch prototypes. 
These additions improve accuracy; however, they also make the model more complex. Some methods also deviate from the simplicity of  CLIP-style inference: Evi-Steer runs adapters inside both encoders, and BiomedCCPL runs the text encoder for every class on each test image (since it conditions its prompts on each test image). It is also unclear how much of the gain needs the added parts. 

For example, with the same BiomedCLIP backbone and the same labeled images, a cosine probe (a fine-tuned image projector on 768-d pre-projection image features) outperforms the prompt-learning method of BiomedCoOp at 16 shots (75.09\% against 72.42\% on average).
We therefore ask how far one can go by adding nothing: keep BiomedCLIP's classifier and inference unchanged, and retrain a layer it already has.

We propose ConWise-FT, a few-shot VLM adaptation  method that keeps  CLIP-style inference and does not add new parameters.
It finetunes only one layer, as in ProLIP~\citep{Fahes_2026_WACV}: the linear projection that maps image features into the shared image-text space.  
Training starts from the pre-trained weights and uses cross-entropy plus a supervised contrastive (SupCon) loss term~\citep{khosla2020supcon} that enforces better clustering of class features.  
After training, the projector is blended back towards the pre-trained one, as in WiSE-FT~\citep{wortsman2022robust}, by mixing the trained and the pre-trained weight matrices. The mixing weight ($\alpha$) is chosen on the validation set. 
This describes one training run with one setting of the hyperparameters (learning rate, SupCon weight and SupCon temperature), which we call a configuration. 
The full method uses many configurations, not one, for the reason explained next. 

Hyperparameters are hard to choose in the few-shot setting. 
With at most four validation images per class, choosing a configuration on validation is close to a random pick. 
On the six datasets we examined, the chosen configuration is no more accurate (on the test set) than one drawn at random from the grid (Section \ref{sec:ablation}). 
Some earlier methods skip this step: CoOp trains for a fixed schedule and reports the last epoch~\citep{zhou2022coop}; ProLIP and CLAP report validation-free training results~\citep{Fahes_2026_WACV,silva2024closer}. 
Our method ConWise-FT does not choose a configuration. 
Instead, we train every configuration of a fixed grid (432 in total). 
Every configuration starts from the same pre-trained projector and is blended back towards it with its own mixing weight $\alpha$, which is the only hyperparameter chosen on the validation set. 
Since all of them share the same starting point, the 432 blended projectors can then be averaged into a single projector, as in a model soup~\citep{wortsman2022soup}. 
All of this is affordable: training one linear layer on cached features (image features computed once and stored) is cheap enough to run the whole grid in one batched pass. On cached features, training the whole grid takes a median of 11 seconds at one shot and 93 seconds at sixteen shots on one GPU (Section \ref{sec:exp-comparison-with-previous}). 
Methods that train prompts, adapters or weights inside the encoders would need a full training run per configuration.

We validate our method on the BiomedCoOp benchmark~\cite{biomedcoop2025}. It has $11$ medical image datasets from $9$ imaging modalities, and we use its released data splits. Our contributions are:
\begin{itemize}
  \item \textbf{ConWise-FT: A new VLM adaptation method for few-shot data.} ConWise-FT fine-tunes only one existing layer, averages the projectors trained on a fixed grid instead of picking one, and achieves state of the art accuracy on the 11-dataset BiomedCoOp benchmark, outperforming all existing  VLM adaptation methods that keep the CLIP-style inference intact  (Section \ref{sec:exp-comparison-with-previous}). Each component in our method is already known. 
  Our contribution is the way we combine them (ablations show that each component is required) and what this combination enables (outperforming all comparable previous methods by a large margin).
  \item \textbf{A cost-accounted, tested comparison} with the strongest biomedical methods on few-shot, base-to-novel and domain-generalization tasks.
  We compare the number of trainable parameters and inference costs from released code (Table \ref{tab:cost}). We run paired significance tests where per-dataset results are available (Appendix \ref{app:tests}). 
\end{itemize}

\section{Related Work}

\paragraph{Prompt learning.} CoOp~\citep{zhou2022coop} replaces hand-written prompts with learned context vectors; CoCoOp~\citep{zhou2022cocoop}, KgCoOp~\citep{yao2023kgcoop} and ProGrad~\citep{zhu2023prograd} condition or regularise them, MaPLe~\citep{khattak2023maple} prompts both branches, and PLOT~\citep{chen2023plot} matches several prompts to local features. In the biomedical domain, BiomedCoOp~\citep{biomedcoop2025} established the 11-dataset benchmark we use, BiomedCCPL~\citep{cui2026biomedccpl} adds visual-grounding adaptive prototypes (VGAP) and causal disentanglement, Evi-Steer~\citep{koleilat2026evisteer} adds evidential steering inside both encoders, Biomed-DPT~\citep{biomedDPT2025} tunes prompts in both branches, and CLIP-SVD~\citep{koleilat2026clipsvd} fine-tunes the singular values of both encoders' weight matrices. vMFCoOp~\citep{vMFCoOp2025} reports on a 14-dataset benchmark that includes UK Biobank data, without per-dataset few-shot results, which prevents comparison with our results.

\paragraph{Adapters and probes.} CLIP-Adapter~\citep{gao2024clipadapter} and Tip-Adapter~\citep{zhang2022tipadapter} add residual MLPs or key--value caches on frozen features; TaskRes~\citep{yu2023taskres} learns a residual on the text classifier; LP++~\citep{huang2024lppp} and CLAP~\citep{silva2024closer} revisit linear probing with text-informed initialisation and constraints; MMA~\citep{yang2024mma} adapts both branches and CLIP-LoRA~\citep{zanella2024cliplora} adds low-rank updates to both encoders. ProLIP~\citep{Fahes_2026_WACV} is the closest prior work: it fine-tunes the image projection layer of CLIP with cross-entropy and an $\ell_2$ penalty towards the initial weights, with a fixed schedule. 
Our ConWise-FT differs in the SupCon term, in a post-hoc blend chosen on validation in place of a fixed penalty, and in its evaluation protocol on medical data.

\paragraph{Weight interpolation.} WiSE-FT~\citep{wortsman2022robust} interpolates between zero-shot and fine-tuned weights and model soups~\citep{wortsman2022soup} average fine-tuned models; we do both for a single linear layer, where each costs one matrix addition.
\paragraph{Comparative summary.} Most of the existing methods change how a test image is classified: prompt tokens in one or both encoders, image-conditioned prompts that require text-encoder passes per test image, adapters, or caches of training features. ConWise-FT adds no new parameters; it fine-tunes one existing weight matrix, BiomedCLIP's image projection, and keeps both text and image encoders frozen, so the deployed model has exactly the architecture and inference cost of zero-shot BiomedCLIP.

\section{Method}
\label{sec:method}

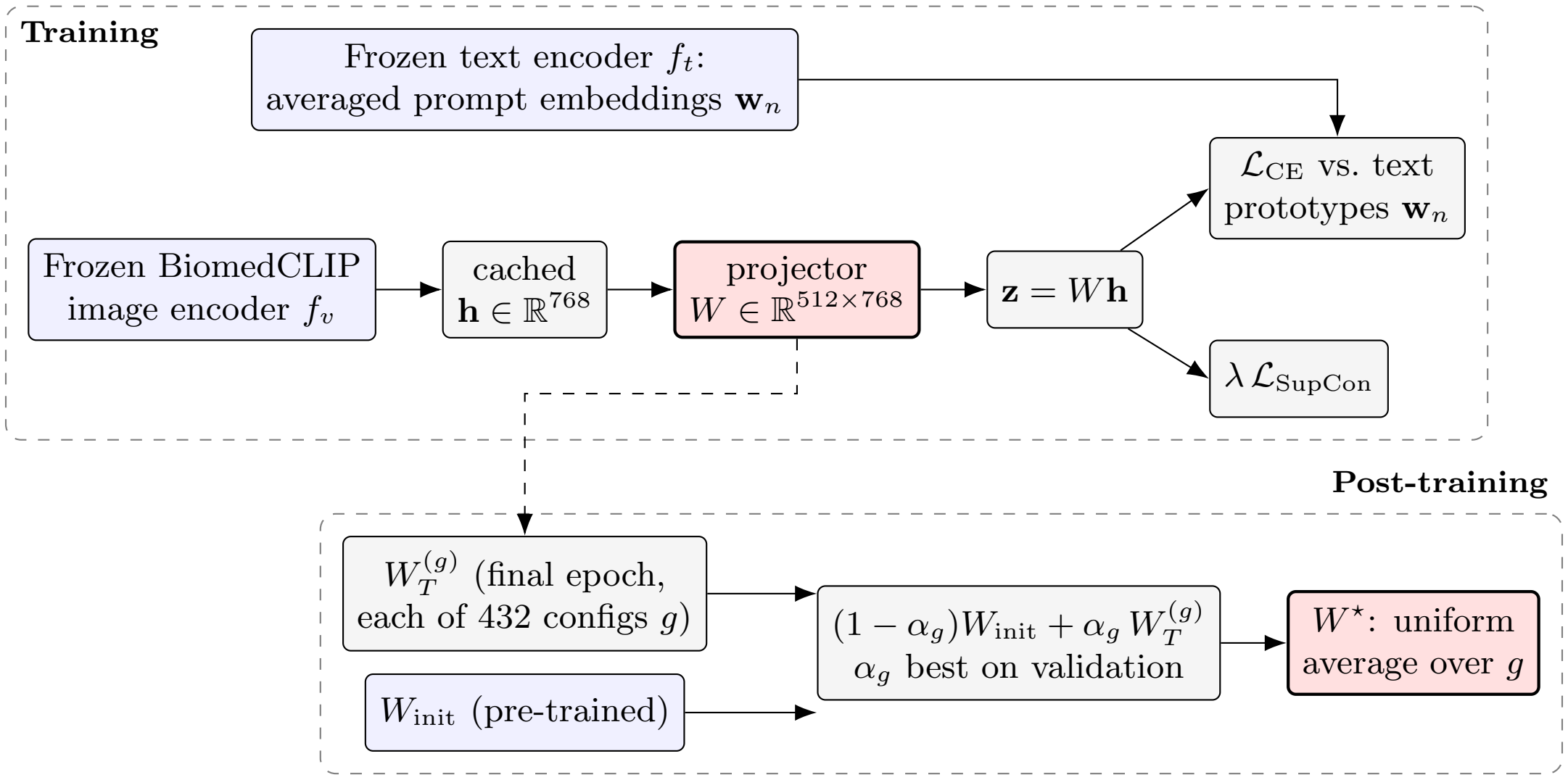
\begin{figure}[t]
\centering
\begin{tikzpicture}[
  font=\footnotesize, node distance=4mm and 6mm,
  frz/.style={draw, rounded corners=2pt, fill=blue!6, minimum height=7mm, align=center},
  trn/.style={draw, rounded corners=2pt, fill=red!12, thick, minimum height=7mm, align=center},
  op/.style={draw, rounded corners=2pt, fill=gray!8, minimum height=7mm, align=center},
  arr/.style={-{Latex[length=2mm]}}]
  \node[frz] (img) {Frozen BiomedCLIP\\image encoder $f_v$};
  \node[op, right=of img] (cache) {cached\\$\mathbf{h}\in\mathbb{R}^{768}$};
  \node[trn, right=of cache] (W) {projector\\$W\in\mathbb{R}^{512\times768}$};
  \node[op, right=of W] (z) {$\mathbf{z}=W\mathbf{h}$};
  \node[op, above right=1mm and 6mm of z] (ce) {$\mathcal{L}_{\mathrm{CE}}$ vs.\ text\\prototypes $\mathbf{w}_n$};
  \node[op, below right=1mm and 6mm of z] (sc) {$\lambda\,\mathcal{L}_{\mathrm{SupCon}}$};
  \node[frz, above=10mm of cache] (txt) {Frozen text encoder $f_t$: \\ averaged prompt embeddings $\mathbf{w}_n$};
  \draw[arr] (img) -- (cache); \draw[arr] (cache) -- (W); \draw[arr] (W) -- (z);
  \draw[arr] (z) -- (ce.west); \draw[arr] (z) -- (sc.west);
  \draw[arr] (txt.east) -| (ce.north);
  \node[op, below=18mm of cache] (wT) {$W_T^{(g)}$ (final epoch,\\ each of 432 configs $g$)};
   \node[frz, below=2mm of wT] (wi) {$\Winit$ (pre-trained)};
  \node[op, right=10mm of wT, yshift=-4.5mm] (mix) {$(1-\abl_g)\Winit+\abl_g\,W_T^{(g)}$\\$\abl_g$ best on validation};
  \node[trn, right=of mix] (sel) {$W^\star$: uniform\\average over $g$};
  \draw[arr] (wT.east) -- (mix.west |- wT.east);
  \draw[arr] (wi.east) -- (mix.west |- wi.east);
  \draw[arr] (mix) -- (sel);
  \draw[arr, dashed] (W.south) |- ++(0,-5mm) -| (wT.north);
  \begin{scope}[on background layer]
    \node[draw=gray, dashed, rounded corners, inner sep=2mm, fit=(img)(txt)(ce)(sc), label={[anchor=north west, font=\scriptsize\bfseries]north west:Training}] {};
    \node[draw=gray, dashed, rounded corners, inner sep=2mm, fit=(wi)(wT)(mix)(sel), label={[anchor=south east, font=\scriptsize\bfseries]north east:Post-training}] {};
  \end{scope}
\end{tikzpicture}
\caption{ConWise-FT. Only the image projection layer (red) is trained, on features cached once from the frozen encoder. All 432 grid configurations train in one batched run; each is blended with $\Winit$ at its own validation-selected $\abl_g$, and the blends are averaged into $W^\star$.}
\label{fig:method}
\end{figure}

\paragraph{Zero-shot classifier.} Let $f_v$ be the image encoder up to, but excluding, its final projection, so that $\mathbf{h}=f_v(\mathbf{x})\in\mathbb{R}^{768}$ for image $\mathbf{x}$, and let $\Winit\in\mathbb{R}^{512\times768}$ be the pre-trained projection. For each of the $C$ classes, BiomedCoOp's per-class LLM prompts are encoded by the frozen text encoder and averaged into a prototype $\mathbf{w}_n\in\mathbb{R}^{512}$. The zero-shot prediction is $\hat y=\arg\max_n \cos(\Winit\mathbf{h},\mathbf{w}_n)$. ConWise-FT keeps this classifier and replaces $\Winit$ by a learned $W$, initialised at $\Winit$.

\paragraph{Training.} For a batch $B$ with projected embeddings $\mathbf{z}_i=W\mathbf{h}_i$, the logits are $\ell_{i,n}=s\cos(\mathbf{z}_i,\mathbf{w}_n)$ with the frozen logit scale $s$. Cross-entropy places each embedding relative to the prototypes; the supervised contrastive loss~\citep{khosla2020supcon} on the normalised $\tilde{\mathbf{z}}_i$ also arranges embeddings of the same class together and different classes are pushed apart
\begin{equation}
\mathcal{L}_{\mathrm{SupCon}}=\sum_{i\in B}\frac{-1}{|P(i)|}\sum_{p\in P(i)}\log\frac{\exp(\tilde{\mathbf{z}}_i^{\top}\tilde{\mathbf{z}}_p/\tau)}{\sum_{a\in B\setminus\{i\}}\exp(\tilde{\mathbf{z}}_i^{\top}\tilde{\mathbf{z}}_a/\tau)},
\qquad
\mathcal{L}=\mathcal{L}_{\mathrm{CE}}+\lambda\,\mathcal{L}_{\mathrm{SupCon}},
\label{eq:loss}
\end{equation}
where $P(i)$ is the set of other samples in the batch with label $y_i$. Each training image is represented by $V=100$ augmented views (random resized crop and horizontal flip) encoded once, and every epoch iterates over all $K\cdot C\cdot V$ cached views.

\paragraph{Blend.} Training runs for a fixed $T=50$ epochs with no checkpoint selection. The final projector $W_T$ is interpolated with the pre-trained one,
\begin{equation}
W_{\abl}=(1-\abl)\,\Winit+\abl\,W_T,\qquad \abl\in\{0,0.1,\dots,1\},
\label{eq:blend}
\end{equation}
and the $W_{\abl}$ with the highest validation accuracy is kept. This blending is done per configuration setting. Because the projection is linear, this is an exact interpolation between two classifiers that share the text prototypes, and $\abl=0$ recovers the zero-shot model.

\paragraph{Grid average.} Training and blending are repeated for every configuration $g$ of a fixed grid $\mathcal{G}$ (learning rate, SupCon weight $\lambda$ and temperature $\tau$), and the deployed projector is the uniform average of the blended projectors,
\begin{equation}
W^\star=\frac{1}{|\mathcal{G}|}\sum_{g\in\mathcal{G}}\big((1-\abl_g)\,\Winit+\abl_g\,W_T^{(g)}\big),
\label{eq:soup}
\end{equation}
where $\abl_g$ is each configuration's own validation-selected coefficient. All configurations start from $\Winit$ and are anchored to it, so their average stays a projector of the same model; no configuration is selected, and validation enters only through the $\abl_g$.

\begin{algorithm2e}[t]
\caption{ConWise-FT. Grid $\mathcal{G}$: learning rate $\in\{5\!\times\!10^{-5},10^{-4},2.5\!\times\!10^{-4},5\!\times\!10^{-4},10^{-3},2.5\!\times\!10^{-3},5\!\times\!10^{-3},10^{-2}\}$, $\lambda\in\{0,0.05,0.1,0.25,0.5,1,2,5,10\}$, $\tau\in\{0.01,0.02,0.05,0.1,0.2,0.5\}$ (432 configurations). Adam, batch 64, $T=50$, $V=100$.}
\label{alg:conwise}
\KwIn{frozen image encoder $f_v$, pre-trained projection $\Winit$, text prototypes $\{\mathbf{w}_n\}$, $K$-shot training and validation sets, grid $\mathcal{G}$}
Cache $\mathbf{h}=f_v(\mathbf{x})$ for $V$ augmented views of every training image and for every validation image\;
$W^{(g)}\leftarrow\Winit$ for all $g\in\mathcal{G}$\;
\For{$t=1,\dots,T$}{\For{each batch of cached views}{update every $W^{(g)}$ with Adam on $\mathcal{L}_{\mathrm{CE}}+\lambda_g\mathcal{L}_{\mathrm{SupCon}}$ (Eq.~\ref{eq:loss}), all $g$ in one batched step}}
\For{$g\in\mathcal{G}$}{$\abl_g\leftarrow$ the $\abl\in\{0,0.1,\dots,1\}$ of highest validation accuracy for $(1-\abl)\Winit+\abl W^{(g)}$}
\Return $W^\star=\frac{1}{|\mathcal{G}|}\sum_g\big((1-\abl_g)\Winit+\abl_g W^{(g)}\big)$\;
\end{algorithm2e}

\paragraph{Hyperparameters.} The grid is shared by every dataset and shot count, includes $\lambda=0$ (i.e., no SupCon loss), and none of it is selected. In Section~\ref{sec:ablation}, we compare the average with per-cell selection (the configuration with the highest validation accuracy averaged over seeds, ties broken by validation loss) and with a single default configuration.

\paragraph{Cost.} The encoders run once per training view. Training then works on only 768-dimensional vectors, and all configurations of the grid are trained together as one batched tensor program. The deployed model is a single $512\times768\approx0.39$M-parameter matrix regardless of the grid size, the number of classes or the number of shots, and inference costs one image-encoder pass and one matrix product, the same as zero-shot BiomedCLIP.

\section{Experiments and Results}
\label{sec:experiments}

\paragraph{Benchmark.} We follow the BiomedCoOp benchmark~\citep{biomedcoop2025}: 11 datasets covering 9 modalities, namely BTMRI~\citep{btmri}, BUSI~\citep{busi}, CHMNIST~\citep{chmnist}, COVID-QU-Ex~\citep{covidquex}, CTKidney~\citep{ctkidney}, DermaMNIST~\citep{isic2018,ham10000}, KneeXray~\citep{kneexray}, Kvasir~\citep{kvasir}, LC25000~\citep{lc25000}, OCTMNIST~\citep{octmnist} and RETINA~\citep{hrf,idrid}, with BiomedCoOp's released splits and BiomedCLIP ViT-B/16. The few-shot training and validation images for each seed ($K$ per class for training, $\min(K,4)$ for validation; seeds 1--3) are same as BiomedCoOp's own split.

\paragraph{References.} We report two baseline references in the same setting. \emph{Zero-shot}: BiomedCLIP with the prompt ensemble that ConWise-FT starts from, 52.27\% as reported by BiomedCoOp. \emph{Cosine probe}: a cosine classifier $V\in\mathbb{R}^{C\times768}$ on the raw feature $\mathbf{h}$, randomly initialised and trained with cross-entropy on the same cached views, optimizer, batch size and epochs, with 18 learning rates log-spaced in $[10^{-4},3\!\times\!10^{-2}]$, the learning rate chosen on validation.

\paragraph{Statistical tests.} We test the main differences with two-sided exact Wilcoxon signed-rank tests paired over datasets: each method's accuracy is first averaged over the three seeds of a dataset, so a test has 11 pairs (9 against Evi-Steer) and its smallest attainable $p$-value is 0.001. $p$-values are Holm-corrected over the five shot counts (three for Evi-Steer); we call a difference significant if the corrected $p<0.05$ (Appendix~\ref{app:tests}).

\subsection{The contribution of the text prior}

ConWise-FT retrains the image projector $W$ of BiomedCLIP, which maps the pre-projection image feature $\mathbf{h}$ into the joint image--text embedding space, and classifies each image by the cosine similarity between its projected feature and a set of fixed text prototypes. Because the joint space is 512-dimensional, a trainable projection followed by fixed prototypes can represent any linear classifier on $\mathbf{h}$; the model is therefore as expressive as a linear classifier on h. The difference lies in the text prototypes, which serve both as the initialization and as a fixed anchor. Table~\ref{tab:references} quantifies the contribution of each through ablated variants that remove the text, freeze the projection, or learn class vectors initialized from the text prototypes.

Two observations follow. First, the text prior matters most when labels are scarce: ConWise-FT outperforms the cosine probe by 10.2 points at one shot, and by about 1.5 points from eight shots onward. Second, keeping the text prototypes fixed is what makes grid averaging and blending effective. When class vectors are instead learned from a random initialization, the same recipe falls below the cosine probe (56.20 vs.\ 62.94\%). Likewise, freezing the projector and learning text-initialized class vectors remains below ConWise-FT at every shot count.

\begin{table}[t]
\centering
\caption{ConWise-FT against zero-shot and cosine probe baseline references. ConWise-FT and the text-free variant average the same 432-configuration grid; the cosine probe selects one of 18 learning rates and the frozen-projection rows one of 5 per (dataset, $K$) on validation. $\Delta$: change of the mean versus ConWise-FT.}
\label{tab:references}
\setlength{\tabcolsep}{4pt}
\begin{tabular}{lcccccc|c}
\toprule
Variant & $K=1$ & $2$ & $4$ & $8$ & $16$ & Mean & $\Delta$ \\
\midrule
Zero-shot (text only) & 52.27 & 52.27 & 52.27 & 52.27 & 52.27 & 52.27 & $-15.43$ \\
Cosine probe on $\mathbf{h}$ (images only) & 48.54 & 54.73 & 65.23 & 71.11 & 75.09 & 62.94 & $-4.76$ \\
ConWise-FT (Ours)& \textbf{58.75} & \textbf{62.21} & \textbf{68.33} & \textbf{72.68} & \textbf{76.54} & \textbf{67.70} & -- \\
\midrule
Learned class vectors, no text & 45.86 & 50.54 & 56.45 & 60.73 & 67.42 & 56.20 & $-11.50$ \\
Frozen $\Winit$, random class vectors & 48.14 & 55.29 & 62.59 & 68.37 & 71.78 & 61.23 & $-6.47$ \\
Frozen $\Winit$, text-init class vectors & 53.52 & 56.86 & 63.30 & 68.20 & 71.85 & 62.75 & $-4.96$ \\
\quad + blend to text & 56.75 & 59.76 & 64.76 & 68.24 & 70.88 & 64.08 & $-3.62$ \\
\bottomrule
\end{tabular}
\end{table}

\subsection{Comparison with published methods}
\label{sec:exp-comparison-with-previous}

\begin{table}[t]
\centering
\caption{Few-shot accuracy (\%) on the 11-dataset BiomedCoOp benchmark with BiomedCLIP, averaged over datasets and 3 seeds. Best mean in \textbf{bold}, second \underline{underlined}. $^\ddagger$run by us under the protocol of Section~\ref{sec:experiments}; $^\dagger$averaged over 10 datasets (without DermaMNIST), not ranked.}
\label{tab:medical}
\setlength{\tabcolsep}{3.2pt}
\begin{tabular}{lcccccc}
\toprule
Method & $K=1$ & $2$ & $4$ & $8$ & $16$ & Mean \\
\midrule
BiomedCLIP 0-shot \venue{NEJM AI 2024} & 42.05 & -- & -- & -- & -- & -- \\
BiomedCLIP + PE \venue{CVPR 2025} & 52.27 & -- & -- & -- & -- & -- \\
Standard LP \venue{ICML 2021} & 47.25 & 54.21 & 61.00 & 65.85 & 69.40 & 59.54 \\
LP++ \venue{CVPR 2024} & 47.24 & 53.18 & 59.02 & 63.69 & 68.35 & 58.30 \\
CoOp \venue{IJCV 2022} & 50.16 & 54.18 & 59.75 & 65.84 & 69.62 & 59.91 \\
KgCoOp \venue{CVPR 2023} & 50.85 & 53.18 & 57.82 & 62.08 & 62.84 & 57.35 \\
ProGrad \venue{ICCV 2023} & 51.88 & 54.71 & 60.42 & 65.61 & 67.13 & 59.95 \\
BiomedCoOp \venue{CVPR 2025} & \underline{57.03} & \underline{59.13} & 63.95 & 68.32 & 72.42 & 64.17 \\
CLIP-SVD$^\dagger$ \venue{TMLR 2026} & 56.35 & 62.63 & 68.02 & 73.26 & 76.46 & 67.34 \\
\midrule
ProLIP, no val.$^\ddagger$ \venue{WACV 2026} & 54.18 & 57.44 & 62.15 & 67.25 & 70.73 & 62.35 \\
ProLIP, val.$^\ddagger$ \venue{WACV 2026} & 54.38 & 58.71 & 64.54 & 70.76 & 72.55 & \underline{64.19} \\
Cosine probe$^\ddagger$ & 48.54 & 54.73 & \underline{65.23} & \underline{71.11} & \underline{75.09} & 62.94 \\
ConWise-FT$^\ddagger$ \venue{Ours}& \textbf{58.75} & \textbf{62.21} & \textbf{68.33} & \textbf{72.68} & \textbf{76.54} & \textbf{67.70} \\
\bottomrule
\end{tabular}
\end{table}

\paragraph{Few-shot classification.} 

Table~\ref{tab:medical} compares ConWise-FT with methods that keep BiomedCLIP's inference path intact: after training, a test image passes once through the image encoder and the projection and is compared with fixed class embeddings, as in zero-shot BiomedCLIP. Compared on the same datasets, ConWise-FT has the highest average accuracy of them at every shot count. It is 1.7, 3.1, 4.4, 4.4 and 4.1 points above BiomedCoOp at 1--16 shots and better on 9 or 10 of its 11 datasets; paired over datasets the difference is significant from four shots on. CLIP-SVD averages 10 datasets, without DermaMNIST; on those, ConWise-FT is ahead on average at every shot (mean 68.86 vs.\ 67.34\%). ProLIP~\citep{Fahes_2026_WACV} also retrains the image projection, with an $\ell_2$ penalty towards $\Winit$; we ran its training procedure on our cached features. Without validation ($\lambda=1/N$, averaged over four learning rates, as its authors recommend) it reaches 62.35\%, and with learning rate and $\lambda$ chosen on validation 64.19\%; ConWise-FT is above both at every shot count, significantly from four shots on (Appendix~\ref{app:tests}). 
BiomedCCPL~\citep{cui2026biomedccpl} is more accurate than ConWise-FT: 71.60\% against 67.70\% on average over 1--16 shots, and 2.7 to 5.7 points higher at every shot count (Appendix~\ref{app:ccpl}).
It builds its prompts from each test image, so the class embeddings cannot be computed once and cached, and the text encoder must run for every class on every image.
Evi-Steer~\citep{koleilat2026evisteer} inserts adapters into both encoders, so every image passes through modules that BiomedCLIP does not have.
It reports only 4, 8 and 16 shots on 9 of the 11 datasets, where it is on par with ConWise-FT (76.65\% against 77.65\% on average; the difference is not significant, Appendix~\ref{app:evisteer}).
Table~\ref{tab:medical}  and our paper reports only methods that keep BiomedCLIP's inference path intact, so these two methods are therefore out of scope of the comparison.
\begin{table}[t]
\centering
\caption{Cost and accuracy. Params: trainable parameters, counted from the released code and configurations. Grad.: encoders that gradients pass through. HPs: granularity at which hyperparameters are set. Acc$_{11}$: mean over 11 datasets and 1--16 shots; $^\dagger$10 datasets (without DermaMNIST, ours achieves 68.86 under same setting).}
\label{tab:cost}
\setlength{\tabcolsep}{3pt}
\begin{tabular}{lrcccc}
\toprule
Method & Params & Grad. & Epochs & HPs & Acc$_{11}$ \\
\midrule
CoOp & 3.1K & text & 100 & shared & 59.91 \\
BiomedCoOp & 3.1K & text & 100 & per dataset & 64.17 \\
CLIP-SVD & 111K & both & 100 & per dataset & 67.34$^\dagger$ \\
ProLIP & 393K & none & 300 & per run, on validation & 64.19 \\
ConWise-FT & 393K & none & 50 & none (grid average) & 67.70 \\
\bottomrule
\end{tabular}
\end{table}

\paragraph{Cost.} Table~\ref{tab:cost} sets accuracy against what each method trains and runs; none of the papers reports training time. On cached features, training all 432 configurations together takes a median of 11\,s per seed at one shot and 93\,s at sixteen (33 runs each, one A100 or RTX PRO 6000 GPU), including the blend scan and averaging.

\subsection{Base-to-novel and domain generalization}

\paragraph{Base-to-novel generalization.} Following BiomedCoOp, the classes of each dataset are split into a base half and a novel half; the model is trained and selected on the base part of the 16-shot draw and evaluated on base-class test images with base prompts and on novel-class test images with novel prompts. 
The papers average over different datasets. BiomedCoOp leaves out BUSI, whose three classes leave a single novel class; CLIP-SVD also leaves out DermaMNIST; and every method scores 100\% on BUSI's novel class. We compare each on its own datasets (Appendix~\ref{app:b2n}, Table~\ref{tab:b2n}). On BiomedCoOp's 10 datasets, ConWise-FT reaches 81.71\% base, 72.41\% novel and a harmonic mean (HM) of 76.78\%: its HM is above BiomedCoOp's (75.07\%) and its novel accuracy is 1.5 points below BiomedCoOp's. ConWise-FT starts from zero-shot BiomedCLIP with BiomedCoOp's prompt ensemble (54.32\% base, 76.83\% novel). Against that starting point, it gains 27.4 points on base classes and loses 4.4 on novel ones, on 7 of the 10 datasets: the projector is shared by all classes, so adapting it to the base classes costs accuracy on the novel ones.

\paragraph{Domain generalization.} BiomedCoOp's repository also defines an out-of-distribution protocol: a model trained with 16 shots on BUSI is evaluated without adaptation on three other breast-ultrasound sets (BUID, BUSBRA, UDIAT), and a model trained on BTMRI on three other brain-MRI sets (BTMRI-P, BTMRI-S, BRISC), each on its official test split and with its own class prompts; blend coefficients are chosen on source validation only. ConWise-FT outperforms alternative methods on average for both datasets. Its predictions do not collapse to one class (balanced accuracy 61.6--82.5\% on every target), but on the breast targets it recalls only about half of the malignant images. Results are given in Table \ref{tab:dg}.

\begin{table}[t]
\centering
\caption{Domain generalization (16 shots, 3 seeds): accuracy (\%) on the source test set and on unseen target sets. Baselines from \citet{koleilat2026evisteer}, Table~2. Avg.\ is the mean over the six targets.}
\label{tab:dg}
\setlength{\tabcolsep}{3.2pt}
\begin{tabular}{l|cccc|cccc|c}
\toprule
& \multicolumn{4}{c|}{Breast ultrasound} & \multicolumn{4}{c|}{Brain MRI} & \\
Method & BUSI & BUID & BUSBRA & UDIAT & BTMRI & -P & -S & BRISC & Avg. \\
\midrule
BiomedCLIP & 59.75 & \underline{75.00} & 66.78 & 61.54 & 56.79 & 52.80 & 55.20 & 52.60 & 60.65 \\
CoOp & 69.49 & 72.22 & \underline{68.28} & 70.49 & 82.37 & 76.77 & 78.13 & 74.87 & 73.46 \\
CoCoOp & 70.20 & 67.59 & 66.55 & 71.54 & 78.45 & 75.43 & 76.62 & 70.20 & 71.32 \\
ProGrad & \underline{71.47} & 69.44 & 67.25 & 69.23 & 82.63 & 78.00 & \underline{79.96} & \underline{76.27} & 73.36 \\
KgCoOp & 70.62 & \textbf{77.78} & \textbf{68.79} & \underline{75.64} & 81.07 & 75.60 & 79.02 & 73.37 & \underline{75.03} \\
GDA & 66.81 & 63.89 & 63.02 & 67.95 & 81.91 & 77.47 & 76.75 & 75.23 & 70.72 \\
CLIP-LoRA & 71.42 & 65.85 & 65.37 & 69.82 & 80.19 & \underline{77.90} & 77.68 & 73.50 & 71.69 \\
BiomedCoOp & 70.34 & 67.59 & 62.90 & 71.67 & \underline{83.30} & 77.60 & 79.52 & 74.50 & 72.30 \\
\midrule
ConWise-FT & \textbf{71.89} & 67.59 & 66.78 & \textbf{80.77} & \textbf{86.22} & \textbf{82.47} & \textbf{80.84} & \textbf{81.47} & \textbf{76.65} \\
\bottomrule
\end{tabular}
\end{table}

\subsection{Components and sensitivity}
\label{sec:ablation}

\begin{table}[t]
\centering
\caption{Components and the role of the grid average on the 11-dataset benchmark (3 seeds). Without SupCon averages the 48 configurations of the grid with $\lambda=0$. Per-cell selection picks one configuration per (dataset, $K$) by validation accuracy. $\Delta$: change of the mean versus ConWise-FT.}
\label{tab:ablation}
\setlength{\tabcolsep}{3.5pt}\begin{tabular}{lcccccc|c}
\toprule
Variant & $K=1$ & $2$ & $4$ & $8$ & $16$ & Mean & $\Delta$ \\
\midrule
ConWise-FT  & 58.75 & 62.21 & 68.33 & 72.68 & 76.54 & 67.70 & -- \\
\;without SupCon & 57.72 & 60.89 & 67.51 & 71.19 & 74.90 & 66.44 & $-1.26$ \\
\;without blend ($\abl_g=1$) & 52.52 & 59.14 & 66.34 & 71.60 & 76.09 & 65.14 & $-2.56$ \\
\;one blend after averaging & 57.39 & 61.13 & 67.01 & 71.25 & 75.06 & 66.37 & $-1.33$ \\
\midrule
Per-cell selection from the grid & 57.53 & 62.87 & 66.87 & 72.46 & 75.69 & 67.08 & $-0.62$ \\
One default configuration & 57.32 & 60.98 & 66.73 & 71.77 & 75.38 & 66.44 & $-1.26$ \\
ProLIP: CE + $\ell_2$ to $\Winit$, LR/$\lambda$ on val. & 54.38 & 58.71 & 64.54 & 70.76 & 72.55 & 64.19 & $-3.51$ \\
ProLIP, no validation ($\lambda=1/N$, 4 LRs) & 54.18 & 57.44 & 62.15 & 67.25 & 70.73 & 62.35 & $-5.35$ \\
ProLIP, average of its 49 grid projectors & 54.73 & 60.84 & 67.09 & 72.25 & 74.91 & 65.96 & $-1.74$ \\
\bottomrule
\end{tabular}

\end{table}

Table~\ref{tab:ablation} removes one component at a time and replaces the average by the usual alternatives. The blend is the largest contribution: averaging unblended projectors loses 2.6 points, 6.2 at one shot, and blending once after averaging loses 1.3, so each configuration needs its own anchor strength. SupCon contributes 1.3 points. Selecting one configuration per (dataset, $K$) from the same grid on validation is 0.6 points below the average, and a single default configuration (learning rate $10^{-3}$, $\lambda=1$, $\tau=0.05$) 1.3 points below. Replacing the recipe with ProLIP's loses 3.5 points with its learning rate and $\lambda$ chosen on validation and 5.4 without validation; averaging ProLIP's own 49 grid projectors instead recovers 1.8 of these points (65.96\%), so the grid average carries over to ProLIP, and the blend and SupCon account for the remaining 1.7.

\paragraph{Why averaging works.} On six datasets (BTMRI, CHMNIST, DermaMNIST, Kvasir, LC25000, RETINA; multiple configurations tie on average for the best validation accuracy.Of one drawn at random from the grid; the grid average is 2.3 and 1.4 points above the selected configuration at 4 and 16 shots. The blended updates share a dominant direction (mean pairwise cosine 0.62--0.64) but disagree on 10--18\% of test images; averaging keeps that direction and cancels much of the rest, and the averaged matrix matches the ensemble of all 432 configurations within 0.5 points.

\section{Discussion}
\label{sec:discussion}

\paragraph{Clinical use.} The deployed model is BiomedCLIP with one weight matrix replaced, so a site that runs zero-shot BiomedCLIP keeps its inference code and cost; re-fitting it needs a few labelled cases per class and minutes on one GPU.

\noindent \textbf{Limitations.} From eight shots on, ConWise-FT is about 1.5 points ahead of a cosine probe trained under the same protocol, and methods that add modules or per-image text-encoder passes, such as BiomedCCPL, remain more accurate. Each configuration's blend coefficient is still chosen on validation sets of at most four images per class; selecting configurations on such sets instead costs 2.0--4.3 points of regret (Appendix~\ref{app:regret}). On the breast-ultrasound targets of the domain-generalization protocol, ConWise-FT favors the benign class.

\section{Conclusion}

Retraining BiomedCLIP's image projection with a supervised contrastive term, blending it back to the pre-trained weights and averaging them on a fixed grid gives the highest average accuracy among methods that keep BiomedCLIP's inference path. It outperforms both baseline references (i.e. zero-shot and cosine probe) at every shot count. Due to its simplicity ConWise-FT can be trained in under 100 seconds per dataset at 16-shots with minimal hardware. We propose it to be used as the new and updated baseline for upcoming VLM few-shot adaptation research.

\bibliography{refs}
\newpage
\appendix

\section{Per-dataset results on the medical benchmark}
\label{app:perdataset}

Table~\ref{tab:perdataset} gives the few-shot accuracy of ConWise-FT on each dataset; the last row is the average reported in Table~\ref{tab:medical}. KneeXray is the weakest dataset at every shot count, between 30 and 40\%; two of its five text prototypes have a cosine similarity of 0.997, so the text gives little to start from.

\begin{table}[h]
\centering
\caption{ConWise-FT few-shot accuracy (\%) per dataset (official splits), mean over 3 seeds, average of the blended projectors of the 432-configuration grid.}
\label{tab:perdataset}
\small
\begin{tabular}{lccccc}
\toprule
Dataset & $K=1$ & $2$ & $4$ & $8$ & $16$ \\
\midrule
BTMRI & 67.72 & 73.71 & 80.41 & 83.23 & 86.51 \\
BUSI & 56.21 & 57.20 & 62.01 & 65.82 & 71.33 \\
CHMNIST & 62.85 & 68.73 & 77.50 & 84.73 & 87.68 \\
COVID-QU-Ex & 67.93 & 71.71 & 72.01 & 75.37 & 81.28 \\
CTKidney & 57.78 & 66.14 & 74.68 & 80.81 & 85.70 \\
DermaMNIST & 45.40 & 49.31 & 60.38 & 62.34 & 63.13 \\
KneeXray & 39.71 & 30.58 & 35.57 & 38.20 & 36.82 \\
Kvasir & 65.67 & 69.28 & 76.08 & 80.89 & 83.28 \\
LC25000 & 82.65 & 84.34 & 91.76 & 93.73 & 96.18 \\
OCTMNIST & 56.00 & 62.63 & 63.23 & 75.47 & 80.00 \\
RETINA & 44.32 & 50.71 & 57.94 & 58.89 & 70.03 \\
\midrule
Average & 58.75 & 62.21 & 68.33 & 72.68 & 76.54 \\
\bottomrule
\end{tabular}
\end{table}

\section{Comparison with Evi-Steer on its 9-dataset subset}
\label{app:evisteer}
\begin{table}[h]
\centering
\caption{Few-shot accuracy (\%) averaged over the 9 datasets of \citet{koleilat2026evisteer} (the benchmark without DermaMNIST and KneeXray), 3 seeds. All rows except ours are the Average column of Evi-Steer's Table~1. Our subscript is the standard deviation over seeds of the dataset-averaged accuracy; Evi-Steer reports none.}
\label{tab:evisteer}
\small
\begin{tabular}{lccc}
\toprule
Method & $K=4$ & $8$ & $16$ \\
\midrule
BiomedCLIP zero-shot & 43.81 & 43.81 & 43.81 \\
CLIP-Adapter & 47.11 & 48.51 & 50.60 \\
CoCoOp & 60.63 & 67.75 & 72.25 \\
KgCoOp & 65.19 & 70.74 & 72.48 \\
LP++ & 65.51 & 70.85 & 75.42 \\
CoOp & 65.52 & 72.36 & 76.26 \\
CLIP-LoRA & 65.93 & 72.47 & 74.75 \\
TIP-Adapter-F & 66.22 & 72.73 & 77.60 \\
ProGrad & 66.33 & 71.76 & 73.98 \\
GDA & 67.34 & 74.92 & 77.23 \\
BiomedCoOp & 67.50 & 72.43 & 77.15 \\
Evi-Steer & \underline{71.43} & \underline{77.33} & \underline{81.18} \\
\midrule
ConWise-FT & \textbf{72.85}$_{\pm1.37}$ & \textbf{77.66}$_{\pm2.18}$ & \textbf{82.44}$_{\pm1.39}$ \\
\bottomrule
\end{tabular}
\end{table}

Per dataset, ConWise-FT is ahead of Evi-Steer on BTMRI, COVID-QU-Ex, CTKidney, Kvasir, CHMNIST, LC25000 and RETINA at 4 shots; on COVID-QU-Ex, CTKidney, Kvasir, CHMNIST, LC25000 and OCTMNIST at 8 shots; and on BTMRI, COVID-QU-Ex, Kvasir, CHMNIST, LC25000 and RETINA at 16 shots. The largest gaps in our favour are RETINA at 4 shots (57.94 vs.\ 49.19) and COVID-QU-Ex at 16 shots (81.28 vs.\ 73.44); the largest in Evi-Steer's favour are OCTMNIST at 4 shots (63.23 vs.\ 72.33), BUSI at 8 shots (65.82 vs.\ 72.74) and CTKidney at 16 shots (85.70 vs.\ 90.11).
None of the three average differences is significant: paired over the 9 datasets, the Wilcoxon signed-rank test gives Holm-corrected $p=1.00$ at each shot count (Appendix~\ref{app:tests}).

\section{Selection regret}
\label{app:regret}

ConWise-FT averages its grid and selects no configuration. For reference, selecting one configuration per (dataset, $K$) on validation pays a regret $\mathrm{Acc}_{\text{best-test}}-\mathrm{Acc}_{\text{val-selected}}$~\citep{hu2023many,saito2020counterfactual} of 4.30, 3.00, 3.63, 1.96 and 2.43 points at 1--16 shots: the grid contains configurations that would be about 3 points better on test, but validation sets of at most four images per class cannot find them. The best-on-test numbers are diagnostics only; every number we report is selection-free or validation-selected.

\section{Significance tests}
\label{app:tests}

Table~\ref{tab:tests} reports the significance of ConWise-FT against the methods. All tests are paired over datasets: for each dataset, both methods' accuracies are averaged over the three seeds, and a two-sided Wilcoxon signed-rank test is applied to the 11 per-dataset differences (9 for Evi-Steer), with the exact null distribution; seeds are not treated as independent observations. Holm's correction is applied over the five shot counts (three for Evi-Steer). With 11 datasets the smallest attainable $p$-value is $2/2^{11}=0.001$, or $0.005$ after Holm's correction over five shot counts; with 9 datasets it is $0.004$, or $0.012$ after correction over three.

\begin{table}[h]
\centering
\caption{ConWise-FT against other methods, paired over datasets. diff.: mean accuracy difference (ConWise-FT minus the other method, points). won: datasets on which ConWise-FT is more accurate. $p$: Holm-corrected two-sided exact Wilcoxon signed-rank $p$-value on the per-dataset, seed-averaged differences. Cosine probe, ProLIP and the text-free variant are our runs (11 datasets, 3 seeds); ProLIP without validation uses $\lambda=1/N$ and averages its four learning rates. BiomedCoOp is from its supplementary Table~S8; its dataset averages match Table~\ref{tab:medical} up to rounding. Evi-Steer is from its Table~1 (9 datasets).}
\label{tab:tests}
\small\setlength{\tabcolsep}{3.5pt}
\begin{tabular}{llccccc}
\toprule
Compared with & & $K=1$ & $2$ & $4$ & $8$ & $16$ \\
\midrule
Cosine probe & diff. & $+10.21$ & $+7.48$ & $+3.09$ & $+1.56$ & $+1.45$ \\
 & won & 11/11 & 11/11 & 10/11 & 8/11 & 10/11 \\
 & $p$ & 0.005 & 0.005 & 0.009 & 0.054 & 0.037 \\
\midrule
ProLIP, no validation & diff. & $+4.57$ & $+4.78$ & $+6.18$ & $+5.43$ & $+5.81$ \\
 & won & 8/11 & 9/11 & 10/11 & 10/11 & 11/11 \\
 & $p$ & 0.064 & 0.064 & 0.029 & 0.020 & 0.005 \\
\midrule
ProLIP, validation & diff. & $+4.37$ & $+3.50$ & $+3.79$ & $+1.92$ & $+3.99$ \\
 & won & 7/11 & 8/11 & 10/11 & 10/11 & 11/11 \\
 & $p$ & 0.107 & 0.107 & 0.027 & 0.041 & 0.005 \\
\midrule
ProLIP, average of & diff. & $+4.02$ & $+1.38$ & $+1.24$ & $+0.43$ & $+1.62$ \\
\quad its 49 projectors & won & 11/11 & 8/11 & 7/11 & 6/11 & 8/11 \\
 & $p$ & 0.005 & 0.13 & 0.25 & 0.58 & 0.16 \\
\midrule
Learned class vectors, & diff. & $+12.89$ & $+11.67$ & $+11.88$ & $+11.95$ & $+9.12$ \\
\quad no text & won & 10/11 & 11/11 & 11/11 & 11/11 & 11/11 \\
 & $p$ & 0.005 & 0.005 & 0.005 & 0.005 & 0.005 \\
\midrule
BiomedCoOp & diff. & $+1.72$ & $+3.09$ & $+4.37$ & $+4.36$ & $+4.11$ \\
 & won & 9/11 & 9/11 & 9/11 & 10/11 & 10/11 \\
 & $p$ & 0.295 & 0.295 & 0.039 & 0.024 & 0.039 \\
\midrule
Evi-Steer & diff. & -- & -- & $+1.42$ & $+0.33$ & $+1.26$ \\
 & won & -- & -- & 7/9 & 6/9 & 6/9 \\
 & $p$ & -- & -- & 1.00 & 1.00 & 1.00 \\
\bottomrule
\end{tabular}
\end{table}

\section{Base-to-novel results per dataset}
\label{app:b2n}

Table~\ref{tab:b2n} groups the published base-to-novel results by the datasets they average, and gives ConWise-FT on the same datasets. BiomedCoOp's protocol leaves out BUSI~\citep{biomedcoop2025}, as do MMA and BiomedCCPL, whose numbers come from \citet{cui2026biomedccpl}; CLIP-SVD's per-dataset table averages 9 datasets, without BUSI and DermaMNIST; Biomed-DPT averages all 11. Table~\ref{tab:b2nper} gives ConWise-FT per dataset. BUSI's novel half is a single class, so its novel accuracy is 100\% by construction. Against the prompt-ensemble zero-shot model it starts from, ConWise-FT loses novel-class accuracy on 7 of the 10 datasets, most on CHMNIST, DermaMNIST and BTMRI (16--21 points).
\begin{table}[h]
\centering
\caption{Base-to-novel generalization (16 shots, 3 seeds), grouped by the datasets each paper averages. HM is the harmonic mean of the average base and novel accuracy. Rows up to BiomedCoOp from \citet{biomedcoop2025}; MMA and BiomedCCPL (HM only) from \citet{cui2026biomedccpl}; CLIP-SVD and Biomed-DPT from their papers. Two untrained references: \emph{single prompt} is BiomedCoOp's zero-shot BiomedCLIP with ``a photo of a [class].''; \emph{prompt ensemble} is zero-shot BiomedCLIP with the mean text embedding of BiomedCoOp's 50 prompts per class, the model ConWise-FT starts from. Bold marks the best trained method. $^\ast$Biomed-DPT's reported value is the arithmetic mean of base and novel accuracy; the harmonic mean is 77.00.}
\label{tab:b2n}
\small
\begin{tabular}{lccc}
\toprule
Method & Base & Novel & HM \\
\midrule
\multicolumn{4}{l}{\emph{10 datasets (without BUSI)}} \\
BiomedCLIP zero-shot, single prompt & 47.84 & 65.42 & 53.81 \\
BiomedCLIP zero-shot, prompt ensemble & 54.32 & 76.83 & 63.64 \\
CoOp & 73.85 & 64.75 & 67.23 \\
CoCoOp & 72.26 & 67.03 & 67.22 \\
KgCoOp & 68.36 & 64.08 & 64.61 \\
ProGrad & 71.67 & 66.93 & 67.43 \\
BiomedCoOp & 76.26 & \textbf{73.92} & 75.07 \\
MMA & -- & -- & 73.53 \\
BiomedCCPL & -- & -- & \textbf{79.98} \\
ConWise-FT & \textbf{81.71} & 72.41 & 76.78 \\
\midrule
\multicolumn{4}{l}{\emph{9 datasets (without BUSI and DermaMNIST)}} \\
BiomedCLIP zero-shot, prompt ensemble & 53.88 & 78.11 & 63.77 \\
CLIP-SVD & 82.64 & 74.31 & 78.25 \\
ConWise-FT & \textbf{83.33} & \textbf{75.03} & \textbf{78.97} \\
\midrule
\multicolumn{4}{l}{\emph{11 datasets}} \\
BiomedCLIP zero-shot, prompt ensemble & 55.16 & 78.94 & 64.94 \\
Biomed-DPT & 78.06 & \textbf{75.97} & 77.02$^\ast$ \\
ConWise-FT & \textbf{81.50} & 74.92 & \textbf{78.07} \\
\bottomrule
\end{tabular}
\end{table}

\begin{table}[h]
\centering
\caption{ConWise-FT base-to-novel accuracy (\%) per dataset, 16 shots, mean over 3 seeds; HM of the averages in the last row.}
\label{tab:b2nper}
\small
\begin{tabular}{lccc}
\toprule
Dataset & Base & Novel & HM \\
\midrule
BTMRI & 85.96 & 77.43 & 81.47 \\
BUSI & 79.49 & 100.00 & 88.57 \\
CHMNIST & 94.33 & 37.41 & 53.57 \\
COVID-QU-Ex & 79.21 & 90.58 & 84.51 \\
CTKidney & 84.73 & 81.81 & 83.24 \\
DermaMNIST & 67.07 & 48.78 & 56.48 \\
KneeXray & 44.74 & 81.51 & 57.77 \\
Kvasir & 87.94 & 61.83 & 72.61 \\
LC25000 & 98.84 & 91.77 & 95.17 \\
OCTMNIST & 91.13 & 71.13 & 79.90 \\
RETINA & 83.10 & 81.84 & 82.47 \\
\midrule
Average & 81.50 & 74.92 & 78.07 \\
\bottomrule
\end{tabular}
\end{table}

\section{Natural Domain Few-shot Results}
\label{app:ndomain}
To test whether the recipe depends on BiomedCLIP, we apply it unchanged to CLIP ViT-B/16~\citep{radford2021clip} on the 11 natural-image datasets of CoOp~\citep{zhou2022coop}, with CoOp's splits and hand-crafted prompts, the same 432-configuration grid, 50 epochs, 100 augmented views per training image and three seeds (Table~\ref{tab:natural}). ConWise-FT averages 76.50\% over 1--16 shots, above Tip-Adapter-F (75.84\%) and the prompt learners, and below PLOT++ (76.66\%), TOGA (77.48\%) and CLIP-LoRA (77.74\%), which fine-tunes both encoders.

\begin{table}[h]
\centering
\caption{Few-shot accuracy (\%) with CLIP ViT-B/16, averaged over the 11 natural-image datasets of CoOp. Baselines from \citet{zanella2024cliplora}, appendix Table~3, and TOGA, supplementary Table~S1}.
\label{tab:natural}
\small\setlength{\tabcolsep}{4pt}
\begin{tabular}{lcccccc}
\toprule
Method & $K=1$ & $2$ & $4$ & $8$ & $16$ & Mean \\
\midrule
CLIP zero-shot~\citep{radford2021clip} & 65.1 & 65.1 & 65.1 & 65.1 & 65.1 & 65.10 \\
CLIP-Adapter~\citep{gao2024clipadapter} & 65.7 & 66.8 & 67.7 & 71.5 & 75.5 & 69.44 \\
CoCoOp~\citep{zhou2022cocoop} & 68.8 & 70.4 & 71.7 & 73.8 & 75.4 & 72.02 \\
MaPLe~\citep{khattak2023maple} & 66.4 & 70.5 & 73.5 & 76.4 & 78.6 & 73.08 \\
CoOp (4 ctx)~\citep{zhou2022coop} & 67.2 & 70.5 & 73.0 & 76.4 & 79.0 & 73.22 \\
KgCoOp~\citep{yao2023kgcoop} & 69.6 & 71.6 & 73.9 & 76.0 & 77.3 & 73.68 \\
CoOp (16 ctx)~\citep{zhou2022coop} & 67.6 & 70.8 & 74.0 & 76.8 & 80.0 & 73.84 \\
ProGrad~\citep{zhu2023prograd} & 69.5 & 72.4 & 74.7 & 77.4 & 79.9 & 74.78 \\
TaskRes~\citep{yu2023taskres} & 70.8 & 72.9 & 74.7 & 78.4 & 80.8 & 75.52 \\
Tip-Adapter-F~\citep{zhang2022tipadapter} & 70.9 & 73.7 & 75.6 & 78.3 & 80.7 & 75.84 \\
PLOT++~\citep{chen2023plot} & 70.7 & 74.0 & 76.9 & 79.6 & 82.1 & 76.66 \\
TOGA~\citep{mohammad2026training} & \underline{72.2} & \underline{75.0} & \textbf{77.9} & \underline{80.0} & \underline{82.3} & \underline{77.48} \\
CLIP-LoRA~\citep{zanella2024cliplora} & \textbf{72.5} & \textbf{75.5} & \underline{77.4} & \textbf{80.3} & \textbf{83.0} & \textbf{77.74} \\
\midrule
ConWise-FT & 71.51 & 73.66 & 76.37 & 79.17 & 81.81 & 76.50 \\
\bottomrule
\end{tabular}
\end{table}

\section{Where the gap to BiomedCCPL comes from}
\label{app:ccpl}

BiomedCCPL's own ablation (its Table~2) separates its modules. Without VGAP, the multi-scale patch-prototype module, its average accuracy is 54.71, 57.21, 62.56, 68.34 and 71.13\% at 1--16 shots, below ConWise-FT at every shot count by 4.0, 5.0, 5.8, 4.3 and 5.4 points. Most of its lead therefore comes from patch-level visual grounding, which reads intermediate patch tokens from three encoder depths, while ConWise-FT only sees the final global embedding. The two operate on different parts of the network; we have not tested combining them.

\end{document}